\documentclass[letterpaper]{article} % DO NOT CHANGE THIS
\usepackage{aaai2027}  % DO NOT CHANGE THIS
\usepackage[hyphens]{url}  % DO NOT CHANGE THIS
\usepackage{graphicx} % DO NOT CHANGE THIS
\usepackage{natbib}  % DO NOT CHANGE THIS AND DO NOT ADD ANY OPTIONS TO IT
\usepackage{caption} % DO NOT CHANGE THIS AND DO NOT ADD ANY OPTIONS TO IT
\usepackage{booktabs}
\usepackage{multirow}
\usepackage{amsmath}
\usepackage{amssymb}

\title{TokenGeo: Dense Differential Token Matching for Zero-Shot UAV-Satellite Geo-Localization}
\author{
    Cong Pan,
    Yueqiang Tang,
    Wentong Li,
    Jie Qin\corresponding
}
\affiliations{
    College of Artificial Intelligence, Nanjing University of Aeronautics and Astronautics
}

\begin{document}

\maketitle

\begin{abstract}
Cross-view geo-localization is commonly learned by matching independently encoded global representations from paired training data, an approach that breaks down in a strictly zero-shot setting where no paired UAV-satellite images of the target region are available. To address this, we propose TokenGeo, a fully training-free framework that reformulates UAV-satellite retrieval as dense token-field matching over frozen foundation model features. First, a frozen feed-forward 3D model canonicalizes multi-frame UAV observations into a weak bird's-eye view, geometrically aligning the UAV token field with satellite imagery without any view synthesis training. Second, we construct a signed Differential Token Field (DTF) from final-layer DINO patch tokens, capturing locally distinctive semantic-textural changes that suppress the ambiguity caused by repetitive visual content. Finally, Reciprocal Correspondence Verification (RCV) and Neighborhood Displacement Consensus (NDC) are proposed to filter spurious matches, converting the dense affinity field into a reliable image-level retrieval score. Extensive experiments on University-1652, SUES-200, and UAV-VisLoc benchmarks demonstrate that TokenGeo achieves performance competitive with, and in several settings surpassing, fully supervised methods, while generalizing directly across datasets without retraining.
\end{abstract}

\begin{links}
    \link{Code}{https://github.com/YQtang04/TokenGeo}
\end{links}

\section{Introduction}
\label{sec:introduction}

Visual geo-localization provides an absolute geographic reference for unmanned aerial vehicles (UAVs) in scenarios where Global Navigation Satellite System (GNSS) signals are unavailable or unreliable. UAV-satellite geo-localization addresses this challenge by retrieving the geo-tagged satellite image that depicts the same location as an onboard aerial observation, enabling position estimation without reliance on external infrastructure.

\begin{figure}[t]
  \centering
  \includegraphics[width=0.98\columnwidth]{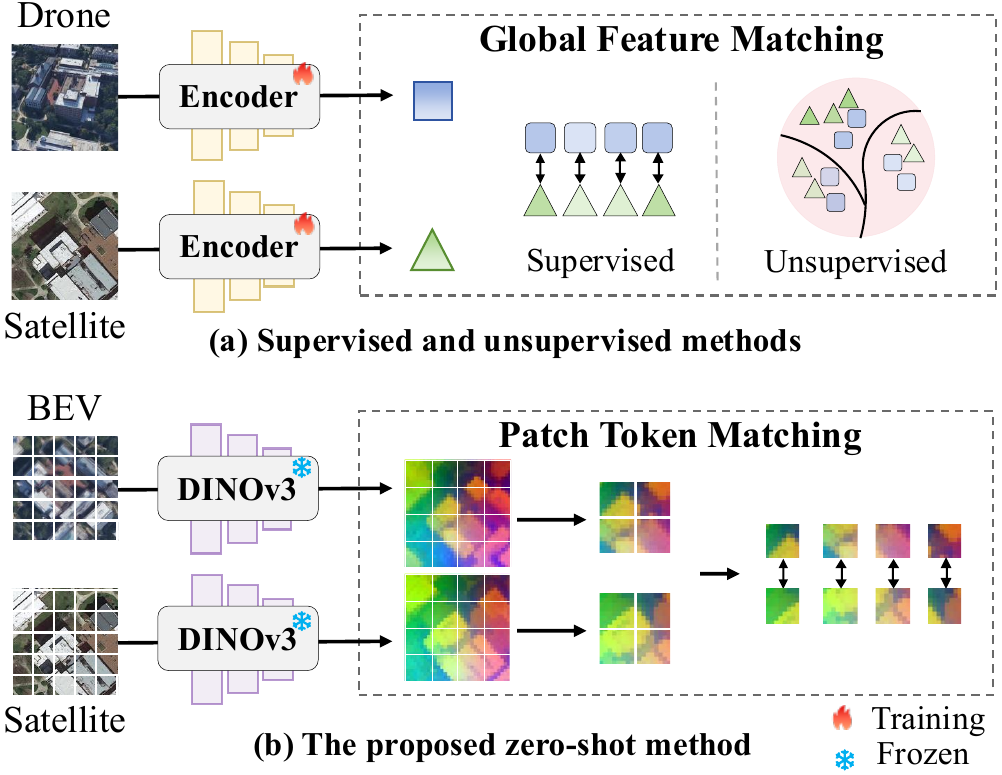}
  \caption{Comparison of geo-localization paradigms. (a) Supervised and unsupervised
  methods train encoders and pool each view into a global descriptor, reducing retrieval to feature similarity. (b) Our proposed zero-shot method canonicalizes the UAV sequence into a weak BEV and matches spatially
  resolved patch tokens from a frozen backbone.}
  \label{fig:zero_shot_challenge}
\end{figure}

The most prevalent existing methods, as illustrated in Figure~\ref{fig:zero_shot_challenge}(a), fall into two categories. Supervised approaches exploit regional alignment, Transformer-based cross-view relations, and discriminative negative sampling to train powerful encoders~\cite{wang2022lpn,dai2022fsra,yang2021l2ltr,zhu2022transgeo,deuser2023sample4geo}. Unsupervised methods reduce annotation cost through clustering, pseudo-labeling, cross-view alignment, and graph calibration~\cite{li2024unleashing,wang2025coarse,chen2026uniabg}. Despite their differences in supervision, both paradigms share a common bottleneck: each view is compressed into a global descriptor, binding retrieval compatibility to the training distribution. Under geographic shift, visual patterns that discriminate one region may be ubiquitous in another, and neither re-association nor fine-tuning is available in a strictly zero-shot setting.

Frozen visual foundation models offer a promising alternative, as their patch-level features encode spatially structured local semantics, appearance, and contextual information without cross-view task training~\cite{oquab2024dinov2,simeoni2025dinov3,keetha2023anyloc}. However, applying them naively through global aggregation forfeits the explicit two-dimensional spatial topology and local variation of the token field---precisely the properties that distinguish one geographic location from another. This loss is especially consequential in UAV-satellite matching: perspective and approximately orthographic views represent the same scene at different locations, scales, and receptive fields. Pooling such viewpoint-misaligned token fields mixes view-specific responses, non-overlapping content, and repetitive appearance before any meaningful spatial comparison can take place.

To address these limitations, we propose \textbf{TokenGeo}, a fully training-free framework that, as shown in Figure~\ref{fig:zero_shot_challenge}(b), reformulates UAV-satellite retrieval as dense token field matching over frozen foundation model features. Rather than collapsing each view into a pair-independent global descriptor, TokenGeo preserves spatially indexed patch representations throughout the entire pipeline and actively reduces viewpoint-induced domain discrepancy before computing cross-view compatibility.

TokenGeo operates in three consecutive stages. First, a frozen feed-forward 3D foundation model, VGGT~\cite{wang2025vggt}, canonicalizes a short multi-frame UAV sequence into a weak orthographic bird's-eye view (BEV), geometrically aligning the UAV token field with satellite imagery without any view synthesis training. Second, we construct a signed \textbf{Differential Token Field (DTF)} from the final-layer DINOv3 patch tokens, which captures locally distinctive semantic-textural changes and suppresses the matching ambiguity caused by repetitive visual content. Third, \textbf{Reciprocal Correspondence Verification (RCV)} removes one-sided and many-to-one token associations, while \textbf{Neighborhood Displacement Consensus (NDC)} eliminates locally unsupported matches. Fixed-capacity Top-$K$ pooling then aggregates the validated local evidence into a reliable image-level retrieval score without any learnable parameters.

TokenGeo satisfies a strict zero-shot constraint: it uses no paired UAV-satellite data from the target region and performs only frozen-model forward inference throughout, without task-specific training, pseudo-label optimization, domain adaptation, or parameter updates. Extensive experiments on University-1652, SUES-200, and UAV-VisLoc benchmarks demonstrate that TokenGeo achieves performance competitive with, and in several settings surpassing, fully supervised methods, while generalizing directly across datasets.

Our contributions are summarized as follows:
\begin{itemize}
  \item We identify premature aggregation of viewpoint-misaligned token
  fields as a key obstacle to zero-shot UAV-satellite retrieval and formulate
  the task as explicit token-domain alignment followed by query-candidate
  local compatibility construction.
  \item We leverage frozen VGGT and DINOv3 to reduce cross-view token-domain discrepancy while preserving the spatial topology and contextual patch representations required for direct comparison.
  \item We develop a fully parameter-free matching pipeline comprising DTF, RCV, NDC, and fixed-capacity aggregation. Evaluation on three benchmarks verifies its accuracy, geographic generalization, and interpretable local correspondence evidence under forward-only inference.
\end{itemize}

\section{Related Work}
\label{sec:related_work}

\subsection{Supervised Cross-View Geo-Localization}
Cross-view geo-localization provides geographic reference information for map-based robot localization, UAV operations~\cite{ding2026hett,fan2026htnav}, and large-scale environmental monitoring. Its central challenge arises from the substantial appearance and geometric discrepancies between ground-level or UAV observations and aerial reference imagery. Early studies learn global representations through metric learning, orientation priors, and spatially aware aggregation~\cite{hu2018cvmnet,liu2019orientation,shi2019safa,shi2020where,shi2020oft,zhu2021vigor}. Subsequent UAV-satellite methods improve fine-grained matching through partitioned and region-level representations~\cite{dai2022fsra,chen2024sdpl,xia2024dac,wang2025egs}, while L2LTR~\cite{yang2021l2ltr} and TransGeo~\cite{zhu2022transgeo} use Transformers to model long-range cross-view relations. Geometry-aware descriptors, local correspondence models, and informative negative sampling further improve robustness to viewpoint variation and discrimination between geographic locations~\cite{zhang2023geodtr,zhang2024geodtrplus,sun2021loftr,deuser2023sample4geo}. Meanwhile, related advances in cross-view synthesis and image-based reconstruction offer tools for reducing geometric discrepancies across strongly mismatched viewpoints~\cite{regmi2018crossview,toker2021coming,schoenberger2016sfm,kerbl2023gaussian,wang2024dust3r}.

\subsection{Unsupervised Cross-View Geo-Localization}
To reduce reliance on paired geographic annotations, unsupervised methods learn cross-view associations from unlabeled imagery. Li et al.~\shortcite{li2024unleashing} generate pseudo-labels through cross-view projection, while knowledge distillation and self-training transfer knowledge without manually paired samples~\cite{tong2025geodistill}. Wang et al.~\shortcite{wang2025coarse} combine clustering-based contrastive learning with cross-view location and intermediate-domain alignment. UniABG~\cite{chen2026uniabg} improves the reliability of noisy cross-view associations through adversarial view bridging and graph correspondence calibration.

\subsection{Zero-Shot Cross-View Geo-Localization}
Although unsupervised methods reduce reliance on manual annotations, their representations may retain regional visual biases and generalize poorly to unseen areas. Several recent efforts explore cross-view localization without target-domain paired training. In training-free visual place recognition, AnyLoc~\cite{keetha2023anyloc} aggregates frozen DINOv2~\cite{oquab2024dinov2} patch features via VLAD for universal retrieval, yet applies global aggregation without bridging the viewpoint gap between UAV and satellite imagery. More recently, Iterative Rendering~\cite{li2024ir} lifts multi-view UAV observations into 3D scenes without paired supervision and iteratively renders orthographic queries guided by candidate satellite targets. In contrast, TokenGeo decouples single-pass feed-forward weak BEV canonicalization from parameter-free dense local token matching over spatially resolved patch tokens under a strict zero-shot constraint.

\begin{figure*}[t]
  \centering
  \includegraphics[width=\textwidth]{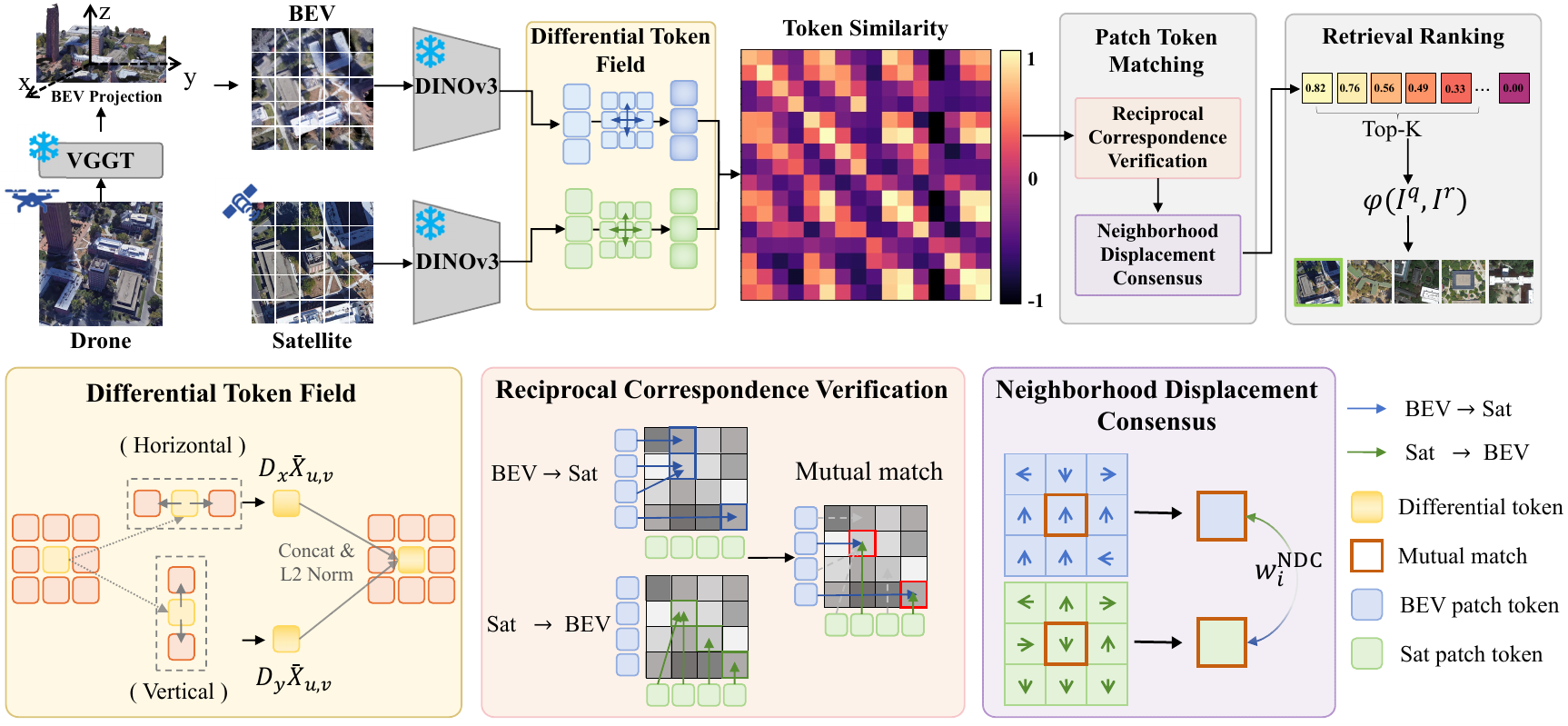}
  \caption{Overview of TokenGeo. Frozen VGGT converts a UAV sequence into a geometry-normalized weak orthographic RGB BEV. Frozen DINOv3 extracts raw patch token fields from the BEV and satellite candidates; signed first-order spatial derivatives form the Differential Token Field (DTF) for dense similarity computation. RCV removes one-sided and many-to-one correspondences; NDC scores each reciprocal match by local displacement agreement. Fixed-capacity Top-$K$ pooling aggregates validated evidence into an image-level retrieval score. All weights remain frozen.}
  \label{fig:method_framework}
\end{figure*}

\section{Method}
\label{sec:method}

\subsection{Problem Formulation and Overview}

Given a UAV image sequence
$\mathcal{I}^{U}=\{I_t^{U}\}_{t=1}^{T}$ and a geotagged satellite
gallery $\mathcal{G}=\{I_j^{S}\}_{j=1}^{M}$, where $U$ and $S$
denote UAV and satellite views, our goal is to retrieve the
satellite image that depicts the location observed by the UAV. We consider a
strict zero-shot setting: no paired UAV-satellite images from the target
region, target-domain adaptation, or cross-view representation learning is
used.

As shown in Figure~\ref{fig:method_framework}, TokenGeo follows three consecutive stages. First, a frozen feed-forward 3D model converts oblique UAV observations into a weak RGB BEV, establishing a geometrically comparable token support. Second, we derive a
first-order differential token field that describes local changes in the
high-level semantic-textural response and improves location discrimination.
Third, reciprocal correspondence verification, neighborhood displacement
consensus, and fixed-capacity aggregation retain reciprocal and spatially
reliable evidence. All geometric and visual foundation models remain frozen.

\subsection{Geometry-Normalized Weak RGB BEV}

\paragraph{Feed-forward multi-view geometry.}
Frozen VGGT reconstructs the UAV sequence in a common 3D frame:
\begin{equation}
  \left\{(\mathbf P_t,\boldsymbol{\Lambda}_t)\right\}_{t=1}^{T}
  =\Psi_{\mathrm{VGGT}}(\mathcal I^U),
  \label{eq:vggt}
\end{equation}
where $\mathbf P_t\in\mathbb R^{H_t\times W_t\times3}$ and
$\boldsymbol{\Lambda}_t\in\mathbb R^{H_t\times W_t}$ are the dense 3D point
and confidence maps. Each $\mathbf P_t(\mathbf u)$ is associated with the RGB
value at pixel $\mathbf u$, and all point maps are expressed in the common
coordinate frame recovered from the input sequence. Given a confidence threshold $\tau_{\mathrm c}$ and valid pixel sets $\mathcal V_t=\{\mathbf u:\boldsymbol{\Lambda}_t(\mathbf u)\ge\tau_{\mathrm c}\}$, we merge high-confidence predictions into a colored point cloud:
\begin{equation}
  \mathcal C=\bigcup_{t=1}^{T}
    \{(\mathbf P_t(\mathbf u),I_t^U(\mathbf u)):
    \mathbf u\in\mathcal V_t\}.
  \label{eq:colored_point_cloud}
\end{equation}
Confidence filtering removes unreliable predictions, while multi-frame fusion increases coverage of surfaces only partially observed in individual UAV images.

Using the second coordinate of the reconstructed frame as an approximate
vertical direction, we select the lowest-coordinate decile of the retained
points and fit a plane to this subset. A minimal rotation then aligns the
estimated plane normal with the vertical axis. This leveling corrects roll and
pitch but preserves the in-plane yaw. It is therefore a geometric
normalization step rather than metric registration to a particular satellite
image.

\paragraph{Weak RGB BEV construction.}
The planar extent of the leveled cloud defines a shared-scale square grid.
Points are orthographically projected to grid cells, and when multiple points
fall into the same cell, the highest point supplies the visible RGB value.
Empty cells are completed by normalized multiscale Gaussian interpolation.
The resulting weak RGB BEV preserves the reconstructed scene layout while
removing most perspective distortion; it does not synthesize unseen texture
or require cross-view training. This image is then passed to DINOv3.

\subsection{First-Order Differential Token Field}

Let $(I^{\mathrm q},I^{\mathrm r})$ be an ordered query-reference pair, where
$\mathrm q$ and $\mathrm r$ denote query and reference views,
with roles exchanged for the two retrieval directions. Frozen
DINOv3 encodes each image $\nu\in\{\mathrm q,\mathrm r\}$ into a $G\times G$
grid $\mathbf X^\nu=\Phi_{\mathrm{DINO}}(I^\nu)\in\mathbb R^{G\times G\times D}$
($G\ge2$, $N=G^2$, $\epsilon>0$) and normalizes each token:
\begin{equation}
  \widetilde{\mathbf x}_{u,v}^\nu
  =\frac{\mathbf x_{u,v}^\nu}
  {\max(\lVert\mathbf x_{u,v}^\nu\rVert_2,\epsilon)},
  \qquad \nu\in\{\mathrm q,\mathrm r\}.
  \label{eq:dtf_input}
\end{equation}

\paragraph{Raw DINO patch-token matching.}
A direct baseline matches the normalized DINO tokens without spatial
differentiation. After row-major flattening, its dense affinity is
\begin{equation}
  A_{ij}^{\mathrm{raw}}
  =(\widetilde{\mathbf x}^{\mathrm q}_i)^\top
   \widetilde{\mathbf x}^{\mathrm r}_j,
  \qquad i,j\in[N].
  \label{eq:raw_affinity}
\end{equation}
For non-degenerate tokens, this is cosine similarity between their absolute
high-level semantic-textural responses. We use it as the \emph{Raw Patch
Matching} baseline in the ablation study. Although it preserves more spatial
detail than global pooling, it treats every patch independently. Repetitive
roofs, roads, and vegetation can therefore produce similarly strong responses
at multiple locations, resulting in ambiguous or many-to-one correspondences.
DTF addresses this limitation by matching how the token response changes
within a neighborhood rather than relying only on isolated content.

For each view $\nu$, we compute signed central differences along the horizontal
and vertical token-grid axes:
\begin{equation}
  \begin{aligned}
    D_x\widetilde{\mathbf{x}}^{\nu}_{u,v}
    &=\tfrac{1}{2}\!\left(
      \widetilde{\mathbf{x}}^{\nu}_{u,v+1}
      -\widetilde{\mathbf{x}}^{\nu}_{u,v-1}
    \right), \\
    D_y\widetilde{\mathbf{x}}^{\nu}_{u,v}
    &=\tfrac{1}{2}\!\left(
      \widetilde{\mathbf{x}}^{\nu}_{u+1,v}
      -\widetilde{\mathbf{x}}^{\nu}_{u-1,v}
    \right).
  \end{aligned}
  \label{eq:central_difference}
\end{equation}
Indices outside the grid use replicate padding. Concatenating along the
channel dimension gives
\(\mathbf f_{u,v}^{\nu}=[D_x\widetilde{\mathbf{x}}^{\nu}_{u,v};
D_y\widetilde{\mathbf{x}}^{\nu}_{u,v}]\in\mathbb{R}^{2D}\), and the DTF
descriptor is explicitly normalized as
\begin{equation}
  \mathbf z_{u,v}^{\nu}
  =\frac{\mathbf f_{u,v}^{\nu}}
  {\max(\lVert\mathbf f_{u,v}^{\nu}\rVert_2,\epsilon)}.
  \label{eq:s1}
\end{equation}
Every non-degenerate DTF descriptor is unit-normalized; a zero-difference
descriptor remains zero.

DTF captures signed local variation in high-level DINO responses, emphasizing
neighborhood organization while reducing ambiguity from repetitive content.

\begin{table*}[t]
\centering
\setlength{\tabcolsep}{4.5pt}
{\small
\begin{tabular*}{\textwidth}{@{\extracolsep{\fill}}llccccc@{}}
\toprule
& & \multicolumn{2}{c}{Drone$\rightarrow$Satellite} &
\multicolumn{2}{c}{Satellite$\rightarrow$Drone} & \\
\cmidrule(lr){3-4}\cmidrule(lr){5-6}
Type & Method & R@1 & AP & R@1 & AP & Time \\
\midrule
\multirow{9}{*}{Supervised}
 & Zheng et al.~\shortcite{zheng2020university} & 59.69 & 64.80 & 73.18 & 59.40 & -- \\
 & LPN~\cite{wang2022lpn}                     & 75.93 & 79.14 & 86.45 & 74.79 & 0.005 \\
 & LPN$^{*}$                                  & 84.59 & 86.91 & 82.88 & 85.35 & 0.076 \\
 & FSRA~\cite{dai2022fsra}                    & 84.51 & 86.71 & 88.45 & 83.37 & 0.009 \\
 & FSRA$^{*}$                                 & 89.30 & 90.80 & 87.45 & 89.30 & 0.137 \\
 & MCCG~\cite{shen2024mccg}                   & 89.40 & 91.07 & 95.01 & 89.93 & -- \\
 & MEAN~\cite{chen2025mean}                   & 93.55 & 94.53 & \underline{96.01} & 92.08 & 0.004 \\
 & MEAN$^{*}$                                 & \underline{95.72} & \underline{96.28} & 94.58 & \underline{95.43} & 0.067 \\
 & QDFL~\cite{hu2025qdfl}                     & 95.00 & 95.83 & \textbf{97.15} & 94.57 & -- \\
\midrule
\multirow{2}{*}{Unsupervised}
 & Wang et al.~\shortcite{wang2025coarse}     & 85.95 & 90.33 & 94.01 & 82.66 & -- \\
 & UniABG~\cite{chen2026uniabg}               & 93.62 & 94.61 & 95.43 & 93.29 & 0.008 \\
\midrule
\multirow{4}{*}{Zero-shot}
 & AnyLoc~\cite{keetha2023anyloc}             & 33.83 & 38.07 & 92.87 & 41.50 & 0.063 \\
 & AnyLoc$^{*}$                               & 51.93 & 56.85 & 85.59 & 88.01 & 0.872 \\
 & TokenGeo                                   & 75.99 & 78.91 & 90.44 & 61.53 & 2.796 \\
 & TokenGeo$^{*}$                             & \textbf{98.57} & \textbf{98.85} & \underline{96.01} & \textbf{96.82} & 6.059 \\
\bottomrule
\end{tabular*}
}
\caption{Performance (R@1/AP, \%) and inference time (s) on University-1652. * means reproduced by us with 14-frame sequence input. Best and second-best results are shown in bold and underlined.}
\label{tab:u1652_main}
\end{table*}

\begin{table*}[t]
\centering
\setlength{\tabcolsep}{2.0pt}
{\small
\begin{tabular*}{\textwidth}{@{\extracolsep{\fill}}clcccccccc@{}}
\toprule
& & \multicolumn{4}{c}{Drone$\rightarrow$Satellite}
& \multicolumn{4}{c}{Satellite$\rightarrow$Drone} \\
\cmidrule(lr){3-6}\cmidrule(lr){7-10}
& Method & 150 & 200 & 250 & 300 & 150 & 200 & 250 & 300 \\
\midrule
\multirow{3}{*}{S}
 & LPN
 & 53.75/59.85 & 71.25/76.15 & 82.50/85.82 & 87.50/90.19
 & 80.00/84.08 & 95.00/96.06 & 96.25/97.19 & \underline{98.75}/\underline{99.06} \\
 & FSRA
 & 76.25/81.34 & 90.00/92.10 & 91.25/93.18 & 96.25/97.08
 & 93.75/95.05 & 97.50/98.02 & \textbf{97.50}/97.92 & \underline{98.75}/\underline{99.06} \\
 & MEAN
 & \textbf{95.00}/\textbf{96.04}
 & \underline{97.50}/\underline{98.12}
 & \textbf{97.50}/\textbf{98.12}
 & \textbf{100.00}/\textbf{100.00}
 & \underline{96.25}/\underline{96.88}
 & \underline{98.75}/\underline{99.06}
 & \textbf{97.50}/\textbf{98.12}
 & \textbf{100.00}/\textbf{100.00} \\
\midrule
U & UniABG
 & 86.25/89.05 & \underline{97.50}/97.90
 & \underline{96.25}/\underline{97.08}
 & \underline{98.75}/\underline{98.96}
 & 91.25/92.80
 & \underline{98.75}/\underline{99.06}
 & \textbf{97.50}/\textbf{98.12}
 & 97.50/97.92 \\
\midrule
\multirow{2}{*}{Z}
 & AnyLoc
 & 33.75/42.20 & 50.00/57.76 & 67.50/72.67 & 75.00/78.75
 & 73.75/78.22 & 86.25/89.38 & 95.00/96.09 & 96.25/97.19 \\
 & TokenGeo
 & \textbf{95.00}/\underline{95.82}
 & \textbf{98.75}/\textbf{99.06}
 & \underline{96.25}/96.89
 & 96.25/96.96
 & \textbf{98.75}/\textbf{99.06}
 & \textbf{100.00}/\textbf{100.00}
 & \textbf{97.50}/97.82
 & 97.50/97.86 \\
\bottomrule
\end{tabular*}
}
\caption{Performance comparison (R@1/AP, \%) on SUES-200 at four
altitudes. S/U/Z denote supervised/unsupervised/zero-shot. Best and second-best results are bold and underlined.}
\label{tab:sues_main}
\end{table*}

\subsection{Dense Affinity Construction}
Flattening the two DTF grids in row-major order gives descriptors
$\{\mathbf z_i^{\mathrm q}\}_{i=1}^{N_{\mathrm q}}$ and
$\{\mathbf z_j^{\mathrm r}\}_{j=1}^{N_{\mathrm r}}$, where
$N_{\mathrm q}=N_{\mathrm r}=N=G^2$. Their dense affinity matrix
$\mathbf A\in[-1,1]^{N_{\mathrm q}\times N_{\mathrm r}}$ is
\begin{equation}
  A_{ij}=(\mathbf z_i^{\mathrm q})^\top\mathbf z_j^{\mathrm r},
  \qquad i\in[N_{\mathrm q}],\ j\in[N_{\mathrm r}].
  \label{eq:s1_similarity}
\end{equation}
Here, $[n]=\{1,\ldots,n\}$.
For non-degenerate descriptors, this inner product is cosine similarity; a
zero descriptor contributes zero affinity. The directional nearest-neighbor
maps and strongest query response are
\begin{equation}
  \begin{aligned}
    \pi_{\mathrm q\to\mathrm r}(i)
    &=\operatorname*{arg\,max}_j A_{ij},
    \qquad
    \pi_{\mathrm r\to\mathrm q}(j)
    =\operatorname*{arg\,max}_i A_{ij},\\
    \alpha_i
    &=A_{i,\pi_{\mathrm q\to\mathrm r}(i)}
    =\max_j A_{ij}.
  \end{aligned}
  \label{eq:forward_nn}
\end{equation}
Ties are resolved by the smallest flattened index. These maps form the common
dense correspondence field evaluated independently by RCV and NDC.

\subsection{Reciprocal Correspondence Verification}

RCV retains the edge $i\to\pi_{\mathrm q\to\mathrm r}(i)$ only if the reverse
map returns to $i$, giving the binary mask
\begin{equation}
  \chi_i=\mathbb{I}\!\left[
  \pi_{\mathrm r\to\mathrm q}(\pi_{\mathrm q\to\mathrm r}(i))=i\right],
  \label{eq:mnn}
\end{equation}
where $\mathbb I[\cdot]$ equals one when its condition holds and zero
otherwise. RCV removes one-sided and many-to-one associations without changing
the retained affinity.

\subsection{Neighborhood Displacement Consensus}

NDC operates on both complete directional maps and does not use $\chi_i$.
Let $\boldsymbol\kappa_i^\nu$ be the integer grid coordinate of token $i$ in
view $\nu$. Because both views share the same $G\times G$ grid, their
coordinates have the same scale. The two displacement fields are
\begin{equation}
  \begin{aligned}
    \boldsymbol\delta_i^{\mathrm q\to\mathrm r}
    &=\boldsymbol\kappa_{\pi_{\mathrm q\to\mathrm r}(i)}^{\mathrm r}
      -\boldsymbol\kappa_i^{\mathrm q},\\
    \boldsymbol\delta_j^{\mathrm r\to\mathrm q}
    &=\boldsymbol\kappa_{\pi_{\mathrm r\to\mathrm q}(j)}^{\mathrm q}
      -\boldsymbol\kappa_j^{\mathrm r}.
  \end{aligned}
  \label{eq:directional_displacements}
\end{equation}
For either view $\nu\in\{\mathrm q,\mathrm r\}$, the valid eight-neighborhood
of token $i$ is
\begin{equation}
  \mathcal N^\nu(i)=
  \left\{k\in[N_\nu]\setminus\{i\}:
  \lVert\boldsymbol\kappa_k^\nu-\boldsymbol\kappa_i^\nu
  \rVert_\infty\le1\right\}.
  \label{eq:ndc_neighborhood}
\end{equation}
The forward and reverse support fields are
\begin{equation}
  \begin{aligned}
    \gamma_i^{\mathrm q\to\mathrm r}
    &=\tfrac{1}{|\mathcal N^{\mathrm q}(i)|}\!\sum_{k\in\mathcal N^{\mathrm q}(i)}\!
      \exp\!\Bigl(-\tfrac{\lVert
      \boldsymbol\delta_i^{\mathrm q\to\mathrm r}
      -\boldsymbol\delta_k^{\mathrm q\to\mathrm r}
      \rVert_2^2}{2\sigma_{\mathrm{ndc}}^2}\Bigr),\\
    \gamma_j^{\mathrm r\to\mathrm q}
    &=\tfrac{1}{|\mathcal N^{\mathrm r}(j)|}\!\sum_{k\in\mathcal N^{\mathrm r}(j)}\!
      \exp\!\Bigl(-\tfrac{\lVert
      \boldsymbol\delta_j^{\mathrm r\to\mathrm q}
      -\boldsymbol\delta_k^{\mathrm r\to\mathrm q}
      \rVert_2^2}{2\sigma_{\mathrm{ndc}}^2}\Bigr).
  \end{aligned}
  \label{eq:local_support}
\end{equation}
Only valid boundary neighbors enter the averages, and
$\sigma_{\mathrm{ndc}}>0$ is measured in token-grid units. The bilateral NDC
weight attached to the forward edge is
\begin{equation}
  w_i^{\mathrm{NDC}}=\tfrac{1}{2}\left(
    \gamma_i^{\mathrm q\to\mathrm r}+
    \gamma_{\pi_{\mathrm q\to\mathrm r}(i)}^{\mathrm r\to\mathrm q}
  \right).
  \label{eq:bidirectional_support}
\end{equation}
Thus, NDC measures local displacement agreement independently of the RCV
decision. The two modules meet only in the final evidence.

\subsection{Fixed-Capacity Evidence Aggregation}

\paragraph{Parallel evidence fusion.}
Affinity, RCV, and NDC have distinct roles. Their edge-level fusion is
\begin{equation}
  \beta_i=\chi_i w_i^{\mathrm{NDC}}[\alpha_i]_+,
  \qquad [x]_+=\max(x,0),
  \label{eq:edge_evidence}
\end{equation}
where $\alpha_i$ is the token affinity, $\chi_i$ is the RCV decision,
$w_i^{\mathrm{NDC}}\in(0,1]$ is the NDC weight, and $\beta_i$ is the
resulting edge evidence.

A fixed capacity prevents a few isolated edges from receiving an artificially
large mean score. For retention ratio $\rho\in(0,1]$, define
\begin{equation}
  K=\max\!\left(1,\operatorname{round}(\rho N)\right),
  \label{eq:capacity}
\end{equation}
where $\operatorname{round}$ returns the nearest integer. Let
$\beta_{(1)}\ge\cdots\ge\beta_{(N)}$ include zeros from rejected
or negative edges. The directional image-level score is
\begin{equation}
  \varphi(I^{\mathrm q},I^{\mathrm r})
  =\frac{1}{K}\sum_{\ell=1}^{K}\beta_{(\ell)}.
  \label{eq:image_score}
\end{equation}
The denominator is always the fixed capacity $K$, not the number of surviving
matches; insufficient evidence is therefore diluted by zeros. Images are
ranked by $\varphi(I^{\mathrm q},I^{\mathrm r})$. Exchanging query and
reference roles gives the Satellite-to-Drone score without changing RCV, NDC,
or aggregation.

\begin{table*}[t]
\centering
{\small
\setlength{\tabcolsep}{3.2pt}
\begin{tabular*}{\textwidth}{@{\extracolsep{\fill}}lcccccccc@{}}
\toprule
& \multicolumn{4}{c}{SUES-200$\rightarrow$University-1652}
& \multicolumn{4}{c}{University-1652$\rightarrow$SUES-200} \\
\cmidrule(lr){2-5}\cmidrule(lr){6-9}
Method
& \multicolumn{2}{c}{Drone$\rightarrow$Satellite}
& \multicolumn{2}{c}{Satellite$\rightarrow$Drone}
& \multicolumn{2}{c}{Drone$\rightarrow$Satellite}
& \multicolumn{2}{c}{Satellite$\rightarrow$Drone} \\
\cmidrule(lr){2-3}\cmidrule(lr){4-5}
\cmidrule(lr){6-7}\cmidrule(lr){8-9}
& R@1 & AP & R@1 & AP
& R@1 & AP & R@1 & AP \\
\midrule
\multicolumn{9}{@{}l}{\textit{Supervised transfer}} \\
LPN~\cite{wang2022lpn}
 & 50.50 & 54.47 & 61.34 & 65.22
 & 41.25 & 46.90 & 35.00 & 41.82 \\
FSRA~\cite{dai2022fsra}
 & 51.36 & 56.06 & 64.62 & 68.47
 & 57.50 & 63.84 & 63.75 & 69.88 \\
MEAN~\cite{chen2025mean}
 & 68.62 & 72.69 & 68.05 & 72.35
 & 77.50 & 80.85 & 87.50 & 89.73 \\
\midrule
\multicolumn{9}{@{}l}{\textit{Unsupervised transfer}} \\
UniABG~\cite{chen2026uniabg}
 & 53.92 & 59.26 & 59.06 & 63.82
 & 70.00 & 75.30 & 83.75 & 86.95 \\
\midrule
\multicolumn{9}{@{}l}{\textit{Zero-shot}} \\
AnyLoc~\cite{keetha2023anyloc}
 & 51.93 & 56.85
 & \underline{85.59} & \underline{88.01}
 & 33.75 & 42.20 & 73.75 & 78.22 \\
TokenGeo (DINOv2)
 & \underline{95.72} & \underline{96.41}
 & 84.88 & 86.94
 & \underline{92.50} & \underline{93.83}
 & \underline{92.50} & \underline{93.33} \\
TokenGeo (DINOv3)
 & \textbf{98.57} & \textbf{98.85}
 & \textbf{96.01} & \textbf{96.82}
 & \textbf{95.00} & \textbf{95.82}
 & \textbf{98.75} & \textbf{99.06} \\
\bottomrule
\end{tabular*}
}
\caption{Cross-dataset performance (R@1/AP, \%) under two transfer directions. Supervised and unsupervised methods are trained on the source dataset only. TokenGeo uses no paired data from either dataset. Bold/underlined: best/second-best.}
\label{tab:cross_dataset}
\end{table*}

\begin{table}[t]
\centering
{\small
\setlength{\tabcolsep}{2pt}
\begin{tabular*}{\columnwidth}{@{\extracolsep{\fill}}llcccc@{}}
\toprule
Model & Setting & Source & R@1 & AP & Dis@1 \\
\midrule
\multirow{8}{*}{Game4Loc}
 & \multirow{4}{*}{Fine-tuned} & Univ.-1652 & 73.91 & 82.05 & 170.23 \\
 & & SUES-200  & 74.44 & 81.95 & 150.22 \\
 & & DenseUAV  & 77.09 & 83.82 & \underline{139.34} \\
 & & GTA-UAV   & \underline{80.20} & \textbf{87.83} & \textbf{122.87} \\
\cmidrule(lr){2-6}
 & \multirow{4}{*}{Zero-shot} & Univ.-1652 & 9.61 & 14.73 & 2285.08 \\
 & & SUES-200  & 16.71 & 22.93 & 1959.02 \\
 & & DenseUAV  & 18.79 & 23.65 & 2051.58 \\
 & & GTA-UAV   & 24.94 & 33.15 & 1689.24 \\
\midrule
AnyLoc   & \multirow{2}{*}{Zero-shot} & None & 46.77 & 54.02 & 1430.71 \\
TokenGeo & & None & \textbf{81.59} & \underline{87.09} & 314.29 \\
\bottomrule
\end{tabular*}
}
\caption{Results on UAV-VisLoc (R@1/AP, \%; Dis@1, m).
Game4Loc~\cite{ji2025game4loc} is tested under fine-tuned and zero-shot settings across four pretraining sources. AnyLoc~\cite{keetha2023anyloc} and TokenGeo use no cross-view training.}
\label{tab:uav_visloc}
\end{table}

\section{Experiments}
\label{sec:experiments}

\subsection{Experimental Setup}

\paragraph{Datasets and protocols.}
We evaluate on University-1652~\cite{zheng2020university},
SUES-200~\cite{zhu2023sues} and UAV-VisLoc~\cite{xu2024uavvisloc}.
University-1652 comprises 1,652 target buildings collected from 72
universities worldwide and provides UAV and satellite observations of each
target. SUES-200 contains 200 target locations and explicitly samples UAV
imagery at 150, 200, 250, and 300 meters, providing controlled changes in
viewing geometry and visible footprint. UAV-VisLoc contains 6,742 geotagged
UAV images and 11 large orthorectified satellite maps spanning diverse
terrains, altitudes, and headings.

We use benchmark-specific but method-consistent input protocols.
University-1652 is evaluated in both single-frame and 14-frame settings,
whereas SUES-200 uses the same 14-frame sequence for every method. Following
the video-level protocol of Video2BEV~\cite{ju2025video2bev}, a frame-based
baseline scores UAV sequence
$\mathcal U_s=\{I_{s,t}^{\mathrm{uav}}\}_{t=1}^{T}$ against satellite image
$I_m^{\mathrm{sat}}$ by averaging its frame-level score $\psi$:
\begin{equation}
  \overline{\psi}(\mathcal U_s,I_m^{\mathrm{sat}})
  =\frac{1}{T}\sum_{t=1}^{T}
  \psi(I_{s,t}^{\mathrm{uav}},I_m^{\mathrm{sat}}).
  \label{eq:video_protocol}
\end{equation}
The same averaging rule is used for Satellite-to-Drone retrieval. TokenGeo
receives exactly the same frames but jointly projects them into one BEV before
matching. UAV-VisLoc instead follows the strict single-frame same-area protocol
of Game4Loc~\cite{ji2025game4loc} for all methods. Further sampling and
bidirectional scoring details are provided in the Appendix. We report Recall@1
(R@1) and average precision (AP) as percentages; UAV-VisLoc additionally
reports the top-1 geographic error Dis@1 in meters.

\paragraph{Comparison settings.}
We group existing methods by the supervision available during cross-view
model construction: supervised (S), unsupervised (U), and zero-shot (Z).
Here, zero-shot means that no paired UAV-satellite data from the target
dataset are used. Training-free is a stricter condition that additionally
excludes task-specific cross-view optimization on any source dataset.
TokenGeo satisfies both conditions: VGGT and DINOv3 remain frozen, with no
pseudo-label optimization, domain adaptation, or parameter update.
Specifically, DINOv3 ViT-B/16 uses LVD-1689M natural-image
weights~\cite{simeoni2025dinov3} by default, and DINOv2
ViT-B/14~\cite{oquab2024dinov2} is also compared in
Table~\ref{tab:cross_dataset}.
We additionally include AnyLoc~\cite{keetha2023anyloc} as a strong
training-free visual place-recognition baseline.

Only Table~\ref{tab:u1652_main} uses $^{*}$ to distinguish its additional
14-frame results; unstarred entries are single-frame. SUES-200 is uniformly
sequence-based, whereas UAV-VisLoc is uniformly single-frame, so neither table
requires this marker. For frame-based baselines, sequence inference is
performed serially and scores are averaged using
Eq.~\eqref{eq:video_protocol}. The reported time is forward latency
per query. TokenGeo timing includes VGGT reconstruction, BEV projection, and
gallery matching; methods in each row receive the same query observations.

\subsection{Comparison with State-of-the-Art Methods}

Tables~\ref{tab:u1652_main} and~\ref{tab:sues_main} compare TokenGeo with
state-of-the-art methods on both benchmarks. On University-1652, TokenGeo
reaches 98.57/98.85 R@1/AP for Drone-to-Satellite retrieval and 96.01/96.82
in the reverse direction, obtaining the best AP in both directions while
remaining competitive with the strongest trained methods in R@1. On SUES-200,
TokenGeo achieves the best 150-m Satellite-to-Drone result (98.75/99.06),
exceeding the strongest trained baseline by 2.50/2.18 points, and reaches
98.75/99.06 and 100.00/100.00 at 200 m. These results demonstrate strong
bidirectional retrieval without cross-view training.

\begin{table}[t]
\centering
{\small
\setlength{\tabcolsep}{3.5pt}
\begin{tabular*}{\columnwidth}{@{\extracolsep{\fill}}lcccc@{}}
\toprule
Method & \multicolumn{2}{c}{Drone$\rightarrow$Satellite}
& \multicolumn{2}{c}{Satellite$\rightarrow$Drone} \\
\cmidrule(lr){2-3}\cmidrule(lr){4-5}
& R@1 & AP & R@1 & AP \\
\midrule
\multicolumn{5}{@{}l}{\textit{Single-frame BEV}} \\
Global Pooling             & 21.67 & 26.62 & 20.97 & 7.11 \\
Raw Patch Matching ($\mathcal{B}$)
                             & 62.88 & 67.17 & 70.19 & 29.51 \\
$\mathcal{B}$ + DTF               & 67.22 & 70.89 & 80.60 & 39.92 \\
$\mathcal{B}$ + DTF + RCV         & 68.77 & 71.94 & 85.59 & 46.90 \\
$\mathcal{B}$ + DTF + RCV + NDC
                             & 75.99 & 78.91 & 90.44 & 61.53 \\
\midrule
\multicolumn{5}{@{}l}{\textit{Multi-frame BEV}} \\
Global Pooling             & 31.10 & 36.67 & 15.12 & 18.09 \\
Raw Patch Matching ($\mathcal{B}$)
                             & 94.44 & 95.34 & 70.47 & 72.31 \\
$\mathcal{B}$ + DTF               & 95.15 & 96.00 & 80.74 & 82.42 \\
$\mathcal{B}$ + DTF + RCV         & 98.29 & 98.49 & 92.15 & 93.20 \\
$\mathcal{B}$ + DTF + RCV + NDC
                             & \textbf{98.57} & \textbf{98.85}
                             & \textbf{96.01} & \textbf{96.82} \\
\bottomrule
\end{tabular*}
}
\caption{Cumulative ablation results on University-1652 (R@1/AP, \%).
$\mathcal{B}$ denotes the Raw Patch Matching baseline.}
\label{tab:u1652_ablation}
\end{table}

\begin{figure*}[t]
  \centering
  \includegraphics[width=0.95\textwidth]{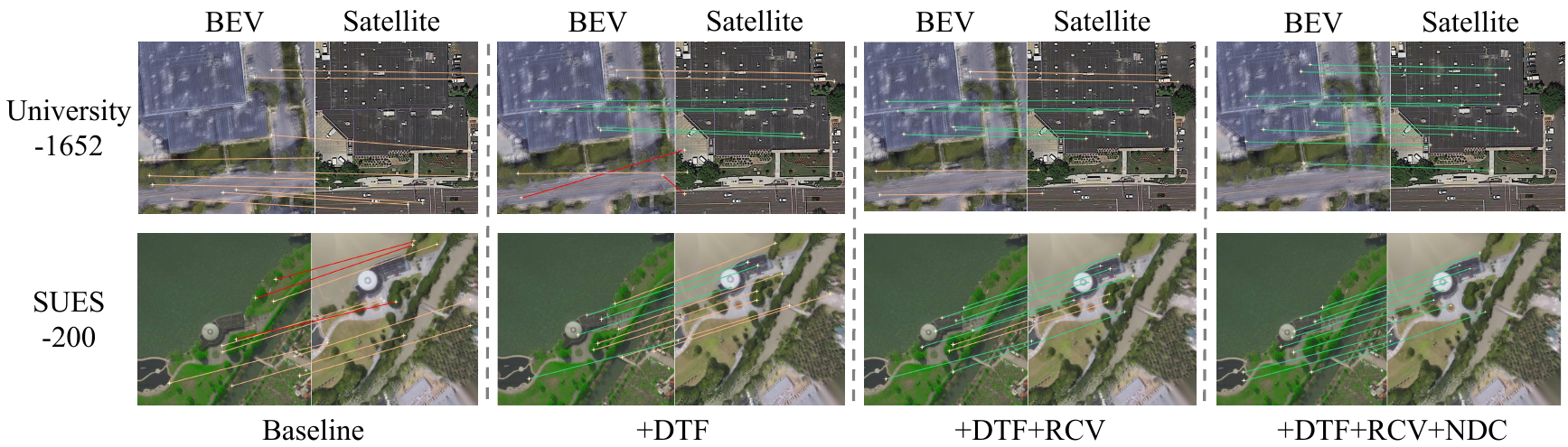}
  \caption{Qualitative correspondence ablation on University-1652 and SUES-200. Red: spurious matches; orange: non-discriminative; green: place-discriminative. Each added component progressively suppresses ambiguous correspondences.}
  \label{fig:correspondence_progression}
\end{figure*}

\begin{figure}[t]
  \centering
  \includegraphics[width=0.84\columnwidth]{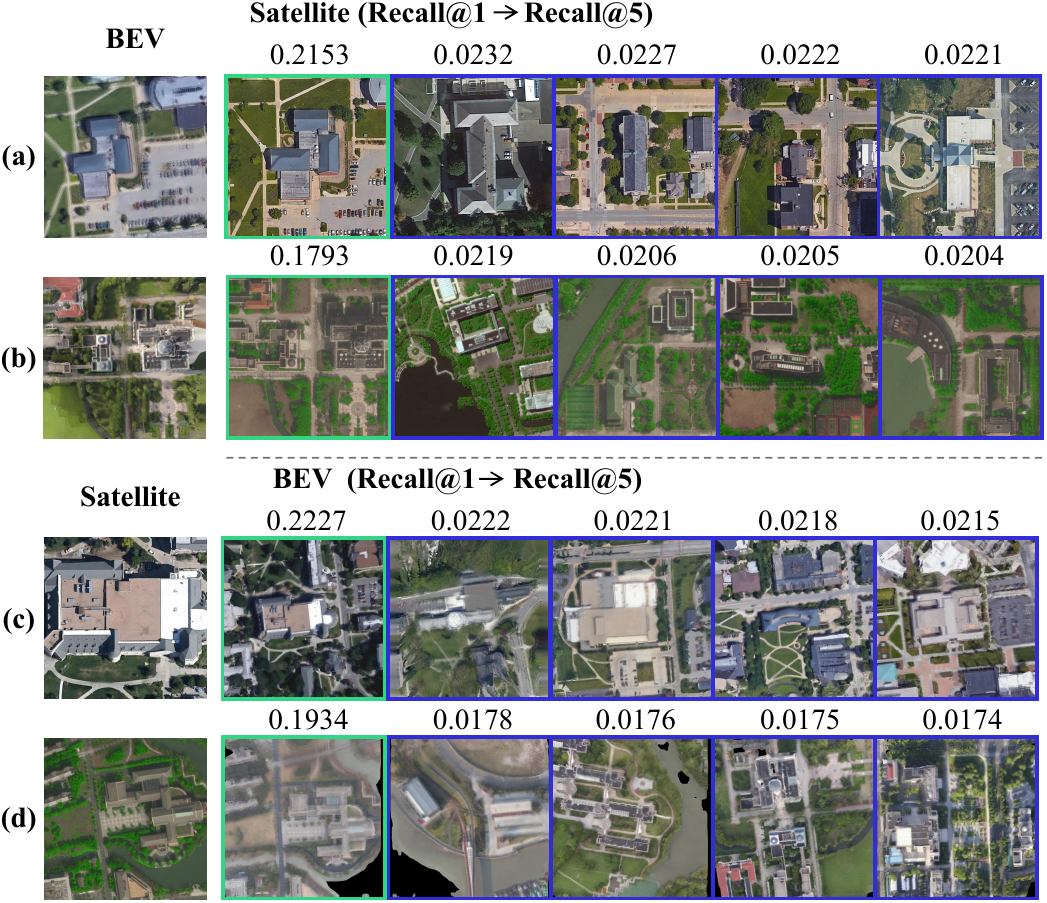}
  \caption{Top-5 bidirectional retrieval results on University-1652 (a, b) and SUES-200 (c, d). Green marks the ground truth, blue marks other candidates, and values are scores.}
  \label{fig:top5_retrieval}
\end{figure}

\subsection{Cross-Dataset Geographic Generalization}

Table~\ref{tab:cross_dataset} reports direct cross-dataset evaluation. We use
the 150m SUES-200 test setting uniformly for all methods to maintain a
consistent cross-dataset protocol; complete results at other altitudes are
provided in the Appendix.
From University-1652 to SUES-200, TokenGeo obtains 95.00/95.82 R@1/AP for
Drone-to-Satellite retrieval and 98.75/99.06 in the reverse direction. From
SUES-200 to University-1652, it retains 98.57/98.85 and 96.01/96.82,
respectively. Its consistent advantage over all source-optimized baselines in
both transfers demonstrates substantially stronger geographic generalization.

\subsection{Generalization to Large-Scale UAV-VisLoc}

UAV-VisLoc evaluates retrieval over large continuous satellite maps and
therefore complements the target-centered University-1652 and SUES-200
benchmarks. Table~\ref{tab:uav_visloc} first reveals substantial source-domain
sensitivity under a fixed learned pipeline: without UAV-VisLoc fine-tuning,
the same Game4Loc model varies from 9.61 to 24.94\% R@1 and from 14.73 to
33.15\% AP solely as its cross-view pretraining source changes. TokenGeo
instead reaches 81.59\% R@1 and 87.09\% AP without cross-view training,
surpassing the best directly transferred Game4Loc checkpoint by 56.65 and
53.94 points, respectively, and the training-free AnyLoc baseline by 34.82
and 33.07 points. Its retrieval accuracy is comparable to target-fine-tuned
Game4Loc, but its larger Dis@1 (314.29 versus 122.87 m) exposes the remaining
gap in metric localization when the exact top-1 tile is missed. The comparison
therefore supports geographic generalization rather than conflating
source-trained transfer, target fine-tuning, and training-free inference.

\subsection{Ablation Study and Visualization}

Table~\ref{tab:u1652_ablation} analyzes the contribution of each pipeline component. Raw Patch Matching substantially outperforms Global Pooling, while cumulative DTF, RCV, and NDC further improve both retrieval directions. Figures~\ref{fig:correspondence_progression} and~\ref{fig:top5_retrieval} provide complementary qualitative evidence. Figure~\ref{fig:correspondence_progression} shows progressively cleaner patch correspondences, and Figure~\ref{fig:top5_retrieval} confirms that the resulting evidence ranks the correct candidate first with a clear score drop thereafter.

\section{Conclusion}

We presented TokenGeo, a zero-shot framework that improves geographic generalization beyond region-specific model preferences. Frozen geometry narrows the token-field gap; DINOv3 provides spatially resolved patch tokens. DTF converts first-order token variations into discriminative evidence; RCV removes one-sided and many-to-one matches, while NDC suppresses locally inconsistent responses. Across University-1652, SUES-200, and UAV-VisLoc, TokenGeo achieves competitive zero-shot accuracy and substantially outperforms source-trained baselines in cross-dataset evaluation. These results show that explicit token-field alignment and candidate-specific local evidence improve the geographic domain generalization of UAV-satellite matching, and suggest that training-free dense matching over frozen foundation features is a viable alternative to paired-data-dependent retrieval frameworks.

\section*{Acknowledgments}
This work was partially supported by the National Natural Science Foundation of China (No. T2625014, No. 62506164), the Natural Science Foundation of Jiangsu Province (No. BK20251387, No. BK20250082), the China Postdoctoral Science Foundation (No. 2026M794732), the Postdoctoral Fellowship Program of CPSF under Grant Number GZC20252739, and the Jiangsu Funding Program for Excellent Postdoctoral Talent (No. 2025ZB489).

\bibliography{aaai2027}

\end{document}